\pdfoutput=1
\documentclass[letterpaper]{article}
\usepackage{aaai2027}
\usepackage[hyphens]{url}
\usepackage{graphicx}
\usepackage{natbib}
\usepackage{caption}
\usepackage{amsmath}
\usepackage{booktabs}
\usepackage{makecell}
\usepackage[protrusion=false]{microtype}

\nocopyright

\newcommand{\causalBoundaries}{138}
\newcommand{\permutationExceptions}{6}
\newcommand{\aboveFiveCount}{10}
\newcommand{\aboveFiveTopCount}{9}
\newcommand{\predictBeatsSphere}{138}
\newcommand{\predictBeatsPermutation}{132}
\newcommand{\predictBeatsSkip}{137}
\newcommand{\predictBelowFivePct}{128}
\newcommand{\predictPplQuartileLow}{0.40}
\newcommand{\predictPplQuartileHigh}{1.97}
\newcommand{\sphereOverPredictKlMin}{10}
\newcommand{\sphereOverPredictKlMax}{353}
\newcommand{\displacementPredictPct}{3.3}
\newcommand{\displacementSpherePct}{8.8}
\newcommand{\displacementPermutationPct}{7.6}
\newcommand{\sphereOverPredictDisplacement}{2.7}
\newcommand{\sphereTrainOnlyMaxPct}{0.36}

\newcommand{\rotationExtraMin}{25}
\newcommand{\rotationExtraMax}{285}

\newcommand{\layerRsqNonFinalMin}{0.895}
\newcommand{\layerRsqFinalMin}{0.416}
\newcommand{\layerRsqFinalMax}{0.878}
\newcommand{\radiusErrorMedianMin}{0.92}
\newcommand{\radiusErrorMedianMax}{4.71}
\newcommand{\radiusErrorTailMin}{4.31}
\newcommand{\radiusErrorTailMax}{22.19}
\newcommand{\centerShiftMaxDeltaRsq}{0.0023}
\newcommand{\shellBaselineMin}{0.066}
\newcommand{\shellBaselineMax}{0.969}
\newcommand{\lawBeatsShell}{6}
\newcommand{\shellUnexplainedRatioMin}{13}
\newcommand{\shellUnexplainedRatioMax}{97}
\newcommand{\positionOnlyMin}{0.008}
\newcommand{\positionOnlyMax}{0.048}
\newcommand{\directionNonFirstMin}{0.842}
\newcommand{\directionNonFirstMax}{0.988}
\newcommand{\withinPositionMin}{0.817}
\newcommand{\withinPositionMax}{0.971}
\newcommand{\axisTransferCosMin}{0.81}
\newcommand{\axisTransferCosMax}{0.995}
\newcommand{\seedRunRsqMin}{0.926}
\newcommand{\seedRunRsqMax}{0.951}

\title{The Direction--Radius Law}
\author{
    Nessim Ben Abbes\textsuperscript{\rm 1,\rm 2},
    Duc Han Le\textsuperscript{\rm 2},
    Sabri Mtibaa\textsuperscript{\rm 1},
    Van-Tam Nguyen\textsuperscript{\rm 2}
}
\affiliations{
    \textsuperscript{\rm 1}Protectline\\
    \textsuperscript{\rm 2}T\'el\'ecom Paris, Institut Polytechnique de Paris\\
    nessim.benabbes@protectline.fr, duc-han.le@telecom-paris.fr, sabri.mtibaa@protectline.fr, van-tam.nguyen@telecom-paris.fr
}

\begin{document}

\maketitle

\begin{abstract}
A transformer hidden state has two geometric coordinates: its direction and its length. In trained language models, these coordinates are not independent. After subtracting a layer's training-set mean, the log-radius is nearly affine in the unit direction:
\[
\log r \approx c + \mathbf{w}^{\top}\hat{\mathbf{u}}.
\]
Thus, direction largely determines length. Exponentiating this relation assigns a unique positive radius to each centered direction, thereby defining a smooth, codimension-one activation manifold. The observed states lie within a thin band around this manifold over the range of directions they visit.

We discovered this relation through affine replacement, which demands more than predictive fit: we preserve each token's direction, replace its radius with the predicted value, and let the unchanged model suffix evaluate the resulting spliced state. Across six decoder-only models ranging from 124M to 7B parameters, a single learned axis explains more than 92.7\% of the held-out variance in log-radius.

The law is descriptive: it captures a regularity among the states visited by the model. Nevertheless, according to the replacement standard, the trained computation both maintains this regularity and depends on it.
\end{abstract}

\begin{links}
\link{Code}{https://github.com/NessimBenA/direction-radius-law}
\end{links}

\section{Introduction}

A transformer block \cite{vaswani2017attention} can be easy to approximate numerically and difficult to replace computationally. The distinction is especially subtle in a residual stream \cite{he2016deep}, where each block adds an update to a large identity path: an approximation can look accurate simply because most of the state was copied. The stronger standard is whether the unchanged suffix can continue from the replacement. Causal mediation, interchange interventions, and activation patching use this replacement standard to test internal variables and mechanisms \cite{vig2020gender,geiger2021causal,zhang2024patching,heimersheim2024patching}. We use it to investigate the geometry preserved by an internal approximation.

Our starting point was affine block replacement. Transformer blocks are nonlinear, but their action over visited states can still admit useful affine structure. Across three discovery models, GPT-2, SmolLM-135M, and Pythia-1.4B, we fitted a linear map plus an offset to a complete block, placed that approximation inside the intact model, and found it less disruptive than skipping the block at 65 of 66 tested boundaries. The important result was not that the block had become linear. It was that an affine description preserved structure that later blocks could still use. The affine form then suggested a geometric decomposition: treat each layer's states as a translated cloud, choose a layer-local origin, and study the action on displacements around it.

That separation determines how the cloud should be viewed. At residual boundary $\ell$, let $\mu_\ell$ be the training-set mean of the layer's states. It is the cloud's barycenter and defines a layer-local origin. Relative to this origin, every state has the exact decomposition
\begin{equation}
h_{\ell,t}-\mu_\ell=r_{\ell,t}\hat u_{\ell,t}.
\label{eq:polar_intro}
\end{equation}
The unit vector $\hat u$ gives the direction of a token's displacement from the layer's typical state, while $r$ gives its distance from that state. Mean subtraction is established in representation analysis: it removes common offsets before principal-component and similarity analysis and makes neural shape comparisons invariant to translation \cite{mu2018all,timkey2021rogue,williams2021shape}. Here it serves as the origin of the geometry itself. Centering removes the cloud's bulk translation so that its internal direction and scale can be studied separately.

Inspecting this centered geometry exposed an unexpected regularity. Radii vary widely, but they vary systematically with direction:
\begin{equation}
\boxed{\quad \log r_{\ell,t}\approx c_\ell+w_\ell^\top\hat u_{\ell,t} \quad}
\label{eq:law}
\end{equation}
The learned vector $w_\ell$ defines an axis of radial expansion and contraction. States aligned with it extend farther from the barycenter; states pointing against it contract. We call this organization the \textbf{direction--radius law}. Exponentiating Equation~\ref{eq:law} assigns one positive radius to each centered direction and therefore defines a smooth radial surface. In plain terms, where a residual state points largely determines how far it lies from the layer's typical state.

Training transforms this geometric baseline. At initialization, residual states occupy a narrow shell, and viewing that shell from a displaced center is consistent with a low-amplitude direction--radius modulation. Along the Pythia-160M trajectory, the fit sharpens, radial variation expands by more than an order of magnitude, and replacing the learned radial relief by a constant radius increasingly changes the output distribution. Independently initialized random and trained endpoints also show opposite aggregate axis alignment. Training therefore turns a low-amplitude initialization geometry into the high-amplitude law found in trained models.

We then turn the law into three controlled geometric operations. \textbf{Predict} preserves a state's exact direction and installs the radius assigned by Equation~\ref{eq:law}. The \textbf{constant-radius sphere} preserves direction but erases the entire radial relief. \textbf{Radii permutation} preserves the position-conditioned radius distribution but attaches those radii to different token directions. The unchanged suffix judges whether each edited state can continue the computation. Distributional KL measures the complete change in next-token predictions, while relative perplexity measures the change on observed targets.

Across six decoder-only models spanning four residual architectures, the same pattern recurs. Direction predicts most held-out radial variation, Predict is the least damaging radial operation, and erasing or mispairing radii harms next-token prediction. Depth profiles, matched-displacement calibration, and the checkpoint trajectory show where this organization holds, how it develops, and where it weakens. The result is a learned geometric organization of the residual stream: direction indexes radial scale, and the resulting radius can usually substitute for the observed one inside the intact computation.

\section{Related Work}

This paper joins geometric analysis with an operational standard for internal structure. Causal mediation and interchange interventions replace internal variables to test whether an unchanged computation can continue through them \cite{vig2020gender,geiger2021causal}. Activation patching and circuit discovery apply the same principle to transformer components and states \cite{conmy2023automated,zhang2024patching,heimersheim2024patching}. Our full-block affine replacement uses this standard as a discovery instrument. Radial replacement then applies it to the geometric organization that the affine analysis exposed.

The geometry of a representation depends on where its origin is placed. Mean subtraction and dominant-component removal have long been used to expose structure in word embeddings \cite{mu2018all}; layerwise standardization serves a similar role for contextual transformer representations \cite{timkey2021rogue}; and neural shape metrics explicitly center hidden-layer activity to remove translation before comparing representations \cite{williams2021shape}. Studies of contextual anisotropy, representation degeneration, and changing intrinsic geometry further show that transformer activation clouds have strong offsets and depth-dependent shape \cite{ethayarajh2019contextual,gao2019representation,godey2024anisotropy,machina2024anisotropy,valeriani2023geometry}, and spectral measures trace how that geometry changes from pretraining to post-training \cite{li2025tracing}; our training analysis follows a different quantity, the radius assigned to each direction. We use this established centering operation for a different purpose: the training-set mean becomes a fixed layer-local origin, and the centered cloud is decomposed into direction and radius.

That decomposition also connects to work on extreme coordinates and special positions. Rogue dimensions can dominate geometric measurements without carrying proportional behavioral importance \cite{timkey2021rogue}; massive activations can instead be causally important and persist through depth \cite{sun2024massive}; outlier features emerge during training \cite{he2024outlier}; and attention sinks create distinctive early-position regimes \cite{xiao2024streaming,gu2025sink,barbero2025first}. These phenomena suggest several possible realizations of a radial axis, including a single coordinate, a sink direction, or a leading principal component. We compare those realizations with the learned axis on identical held-out states.

Normalization makes direction and scale natural coordinates of residual computation. LayerNorm and RMSNorm make sublayer inputs approximately invariant to positive rescaling \cite{ba2016layer,zhang2019rmsnorm}, while pre-norm transformers write the resulting update into an unnormalized residual stream \cite{xiong2020layer}, and some neurons regulate output confidence through the final normalization \cite{stolfo2024confidence}. Constant-norm transformers impose hyperspherical states by construction \cite{loshchilov2025ngpt}, whereas normalization-free transformers show that explicit normalization is not required for competitive training \cite{zhu2025transformers}. Concurrent work perturbs activation angle and magnitude separately \cite{aparin2026geometric,vardhan2026disentangling}. We study the relation between those coordinates: a learned directional axis organizes log-radius, training develops that organization, and the predicted radius can be substituted back into the intact model.

\section{Method}
\label{sec:method}

The motivation of the coordinate construction below is to choose a reference point for each layer, expose direction and radial scale around it, modify only the radius, and let the unchanged suffix evaluate the resulting state.

\subsection{Layer-Local Direction and Radius}

The affine description motivates separating a cloud's bulk location from its internal geometry. Let $h_{\ell,t}\in\mathbf{R}^{d}$ be token $t$ at residual boundary $\ell$. The states at that boundary form a translated activation cloud. Its training-set mean $\mu_\ell$ is the barycenter and defines a layer-local coordinate frame:
\begin{equation}
z_{\ell,t}=h_{\ell,t}-\mu_\ell,
\qquad
r_{\ell,t}=\lVert z_{\ell,t}\rVert_2,
\qquad
\hat u_{\ell,t}=z_{\ell,t}/r_{\ell,t}.
\label{eq:polar}
\end{equation}
In this frame, $\hat u_{\ell,t}$ is the direction of the token's displacement from the layer's typical state, and $r_{\ell,t}$ is its distance from that state. Centering separates the cloud's bulk translation from its internal radial organization. The center is estimated only from training blocks, fixed before validation or testing, and never optimized to improve the law. In checkpoint analyses we estimate a separate training-set center for every layer and checkpoint, giving a co-moving frame in which changes in cloud shape are not confused with bulk drift during training.

Radius is strictly positive, and a change from $r$ to $2r$ is naturally comparable across small and large states. Taking $\log r$ turns such multiplicative changes into additive differences. The simplest direction-indexed scaling rule is therefore affine on the unit sphere. It assigns every direction a predicted log-radius,
\begin{equation}
\hat s_\ell(\hat u)=c_\ell+w_\ell^\top\hat u.
\label{eq:predictor}
\end{equation}

At each boundary, the intercept $c_\ell$ and coefficient vector $w_\ell$ are fit by ridge regression on training states:
\begin{equation}
\begin{aligned}
(w_\ell,c_\ell)=\arg\min_{w,c}\;
&\sum_{(\hat u,r)\in\mathcal{D}_{\mathrm{tr}}}
\bigl(\log r-c-w^\top\hat u\bigr)^2\\
&+\lambda\lVert w\rVert_2^2,
\end{aligned}
\label{eq:ridge}
\end{equation}
with the ridge strength $\lambda$ selected on validation blocks.

The fitted rule reads direction through one learned axis. Writing $a_\ell=w_\ell/\lVert w_\ell\rVert_2$ for that axis,
\begin{equation}
w_\ell^\top\hat u=\lVert w_\ell\rVert_2\cos\angle(a_\ell,\hat u),
\label{eq:axis}
\end{equation}
so the predicted log-radius grows with alignment to $a_\ell$ and shrinks against it. The axis may be concentrated in a few hidden coordinates or distributed across many; we measure rather than assume that basis-level realization.

Exponentiating converts the predicted log-radius back to a positive radius and defines the radial graph
\begin{equation}
\begin{aligned}
\rho_\ell(\hat u)&=\exp\bigl(\hat s_\ell(\hat u)\bigr),\\
\mathcal{M}_\ell&=\{\mu_\ell+\rho_\ell(\hat u)\hat u:
\hat u\in\mathrm{S}^{d-1}\}.
\end{aligned}
\label{eq:manifold}
\end{equation}
Because it assigns one positive radius to every direction, $\mathcal{M}_\ell$ is a smooth $(d-1)$-dimensional radial surface around $\mu_\ell$. The surface is a geometric consequence of the fitted scaling rule. We claim that observed states lie near this surface, not that they form it or that it describes their intrinsic dimension. An observed state differs from its direction-assigned radius by the signed log-radial discrepancy
\begin{equation}
\epsilon_\ell(h)=\log r-\hat s_\ell(\hat u).
\label{eq:manifold_residual}
\end{equation}
Supplementary Figure S4 reports the held-out distribution of $\epsilon_\ell$ at the illustrated mid GPT-2 boundary. Predict removes precisely this discrepancy; the other edits erase the entire radial relief or reassign observed radii to different directions.

\subsection{Replacing the Radial Coordinate}

Write the observed log-radius as
\begin{equation}
\log r_i=c+w^\top\hat u_i+\epsilon_i.
\label{eq:radial_decomposition}
\end{equation}
The three core edits preserve every centered direction and change only how radius is assigned.

\paragraph{Predict.}
Predict replaces the observed radius by the radius computed from its direction:
\begin{equation}
 h_i'=\mu+\exp(c+w^\top\hat u_i)\hat u_i.
\label{eq:retraction}
\end{equation}
It preserves the exact centered direction, removes only the residual radial error $\epsilon_i$, and asks whether the predicted radius is a faithful substitute for the observed one. No state is optimized at test time; ``Predict'' refers only to evaluating the fitted formula.

\paragraph{Constant-radius sphere.}
This edit assigns every state the median radius over the complete geometry sample used to fit and assess the law:
\begin{equation}
h_i'=\mu+r_{\mathrm{med}}\hat u_i.
\label{eq:flatten}
\end{equation}
It preserves every direction but places all states on one sphere around $\mu$. It therefore removes all radial variation, including both the direction-predicted term and the residual $\epsilon_i$, and asks whether the native radial organization can be erased. Computing $r_{\mathrm{med}}$ from training states alone changes the model-median sphere KL by at most \sphereTrainOnlyMaxPct\%.

\paragraph{Radii permutation.}
This edit re-pairs directions and observed radii:
\begin{equation}
h_i'=\mu+r_{\pi(i)}\hat u_i,
\label{eq:break}
\end{equation}
where $\pi$ is a one-to-one shuffle within token-position groups. Every direction and the position-conditioned radius distribution are preserved, but each radius is generally attached to a different token direction. This asks whether the tokenwise pairing matters without exchanging first-position and ordinary-position regimes. Numerical ranges for global and secondary shuffles appear in Supplementary Section S4.

The three edits move states by different amounts, so their raw costs mix two effects: which geometric coordinate was changed and how far the state moved. A separate matched-dose experiment removes the size effect. At each dose, a state is displaced by the same Euclidean distance in one of two ways: a radial edit rescales the state along its own direction $\hat u$, while a tangent edit adds a vector of the same norm orthogonal to $\hat u$, changing direction but leaving the radius unchanged to first order. Comparing the two costs at identical displacement isolates the model's sensitivity to radial versus directional change.

In every case, the unchanged suffix is the behavioral judge. For intact next-token distribution $p$ and edited distribution $q$, we report
\begin{equation}
D_{\mathrm{KL}}(p\,\|\,q)
=\sum_v p(v)\log\frac{p(v)}{q(v)}
\label{eq:kl}
\end{equation}
in nats over held-out prediction positions. KL measures the complete distributional change, including changes hidden by an unchanged argmax.

Perplexity is the exponential of cross-entropy, the standard next-token prediction loss \cite{merity2017pointer}. We therefore report the relative perplexity ratio
\begin{equation}
\frac{\mathrm{PPL}_{\mathrm{edit}}}{\mathrm{PPL}_{\mathrm{clean}}}
=\exp(\mathrm{CE}_{\mathrm{edit}}-\mathrm{CE}_{\mathrm{clean}}),
\label{eq:ppl_ratio}
\end{equation}
and express its change as $100(\mathrm{PPL}_{\mathrm{edit}}/\mathrm{PPL}_{\mathrm{clean}}-1)\%$. KL is label-free and measures the full change to the clean next-token distribution; relative perplexity is target-based and corpus-dependent. We compute the ratio for each result row before applying the same model-and-method aggregation used for KL.

\begin{figure*}[t]
\centering
\includegraphics[width=\linewidth]{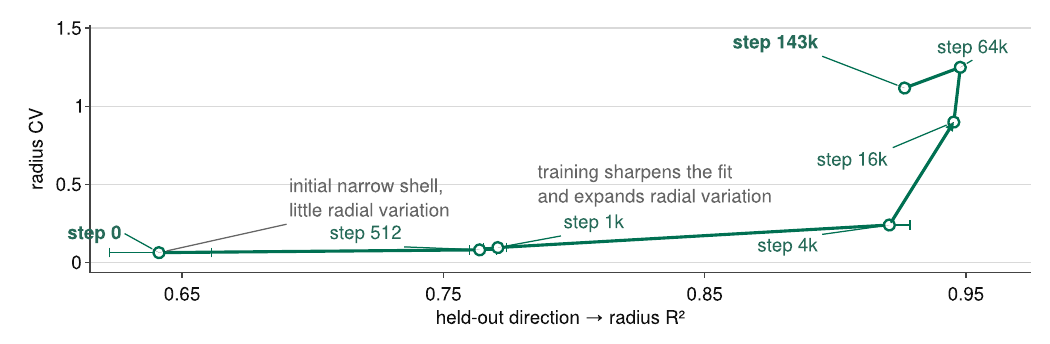}
\caption{Geometric maturation in Pythia-160M. The connected checkpoints follow training order, and every label reports the training step. Position gives median held-out $R^2$ and radius CV over 12 boundaries and five split seeds; each checkpoint has its own training-set center. The trajectory moves from a narrow shell toward broad, predictable radial variation, with a modest late recession. Whiskers span the medians of the five split seeds; Supplementary Figure S1 separates the three coordinates.}
\label{fig:maturation}
\end{figure*}

\subsection{Evaluation Logic}

\begin{figure}[t]
\centering
\includegraphics[width=\columnwidth]{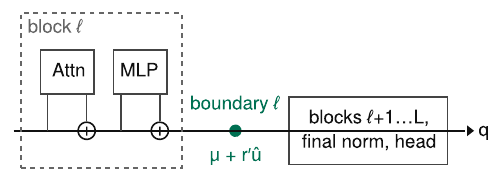}
\caption{Where states are read and edited. A boundary is a block output: the residual stream after the block has added its attention and MLP updates, each computed from a normalized copy of the stream; in Pythia's parallel blocks both updates read the block input. An edit replaces the state at one boundary by $\mu+r'\hat u$, and the unchanged suffix of later blocks, final normalization, and output head produces the edited next-token distribution $q$, compared with the clean $p$ by KL.}
\label{fig:site}
\end{figure}

We test GPT-2 (124M) \cite{radford2019language}, SmolLM-135M \cite{allal2024smollm}, Pythia-160M and Pythia-1.4B \cite{biderman2023pythia}, Qwen2.5-1.5B \cite{qwen2025technical}, and Mistral-7B \cite{jiang2023mistral}. The roster spans GPT-2, GPT-NeoX, Llama-style, and Mistral-style residual architectures. Primary states are block outputs (Figure~\ref{fig:site}): the residual stream after a block has added both its attention and MLP updates, before any normalization \cite{ba2016layer,zhang2019rmsnorm}. Every block output is a boundary and no other site is, which gives 12, 30, 12, 24, 28, and 32 boundaries in roster order, \causalBoundaries{} in total; embedding, sublayer, and normalization outputs are excluded. The final boundary is the last block's output, whose suffix is the final normalization and the output head; earlier boundaries also pass through every later block. States come from 128-token WikiText-2 blocks \cite{merity2017pointer}.

Text blocks are divided 50/25/25 into train, validation, and test partitions. Training blocks determine the center and coefficients; validation blocks select ridge strength; untouched test blocks determine $R^2$. We repeat the primary split over five seeds, or three for Mistral-7B, and form 95\% intervals from 200 complete-block bootstrap draws. These are data seeds. Model seeds enter separately: configuration-random initializations of GPT-2, SmolLM-135M, and Pythia-160M with seed 1729, and four independently pretrained Pythia-160M runs (Supplementary Table S3). The diagnostics answer different questions: held-out $R^2$ measures prediction, $\cos(w,\mu)$ tests the orientation expected from shell centering, and KL and relative perplexity measure substitution. Cross-corpus transfer uses split seed 1729 and reports medians across boundaries. A target-permutation regression with the same dimension and sample count supplies the finite-sample null. Causal evaluation uses separate held-out text.

\section{Experiments}
\label{sec:experiments}

\begin{figure}[t]
\centering
\includegraphics[width=\columnwidth]{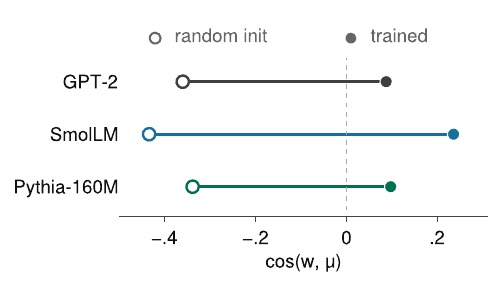}
\caption{Initialization and trained endpoint alignment. Open circles show configuration-random initialization and filled circles show the matching trained architectures; horizontal position is model-median $\cos(w,\mu)$ at split seed 1729. Random endpoints have negative alignment consistent with shell centering, while trained endpoints have the opposite median sign. Because the endpoints are independently initialized, the comparison is an endpoint contrast rather than a traced rotation.}
\label{fig:endpoint-alignment}
\end{figure}

\begin{figure*}[t]
\centering
\includegraphics[width=\linewidth]{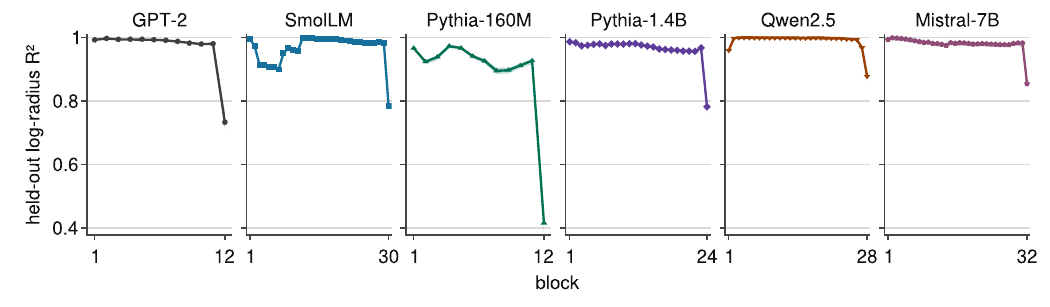}
\caption{Held-out direction--radius prediction at every residual boundary, one panel per model. Each marker is one block output and gives median test-block $R^2$ across split seeds; the shaded band spans the 95\% block-bootstrap intervals of all split seeds and is often thinner than the line. The training-set center and fitted coefficients are fixed before testing. The profile remains strong through most of every stack and weakens at the final block.}
\label{fig:depth}
\end{figure*}

\subsection{Training Builds the Mature Geometry}

Initialization supplies a geometric baseline. If random states lie near a sphere around the network's native zero, expressing that sphere around $\mu$ gives $\log r\approx c-(\mu/R)^\top\hat u$. A centered narrow shell can therefore produce a direction--radius relation before learning. At Pythia-160M step zero, median held-out $R^2$ is $0.641$, while radius CV is only $0.063$. The fitted relation describes a small radial relief around an almost constant shell.

The shell geometry also predicts that the fitted axis points partly against the activation mean. At configuration-random initialization, model-median $\cos(w,\mu)$ is $-0.359$, $-0.433$, and $-0.338$ for GPT-2, SmolLM, and Pythia-160M. The matching trained architectures show the opposite median sign, at $+0.087$, $+0.235$, and $+0.097$ (Figure~\ref{fig:endpoint-alignment}). Across these three architectures, the independently initialized endpoints establish a consistent orientation contrast: trained models do not retain the aggregate shell-centering signature of random networks. A fitted shell baseline, which predicts log-radius from alignment with the mean alone, reaches median held-out $R^2$ between \shellBaselineMin{} (Pythia-160M) and \shellBaselineMax{} (Qwen2.5) in the trained models; the learned axis is higher in all \lawBeatsShell{} and leaves \shellUnexplainedRatioMin{} to \shellUnexplainedRatioMax{} times less variance unexplained.

Training changes three properties of this geometry (Figure~\ref{fig:maturation}). Median $R^2$ rises through the middle of training, peaks near $0.948$ at step 64,000, and ends at $0.927$, reducing unexplained variance by $4.9\times$. The late recession exceeds the spread across split seeds but stays within the \seedRunRsqMin--\seedRunRsqMax{} range of final $R^2$ across four independent pretraining runs (Supplementary Table S3); its cause remains open. Radius CV peaks at $1.249$ and ends at $1.117$, $17.7\times$ its initial value. Across the same checkpoints, the output change caused by constant-radius replacement rises from $0.000396$ to $0.214$ KL, while Predict ends much lower at $0.0206$ KL. The trajectory is not monotonic at every checkpoint, but its direction is clear: training sharpens the law, expands the radial relief it describes, and makes constant-radius replacement increasingly consequential.

\subsection{Held-Out Geometry Across Models and Corpora}

The mature relation generalizes across six decoder-only models and four residual architectures (Figure~\ref{fig:depth}). At the model-median boundary, the learned directional projection explains 92.7--99.9\% of held-out log-radius variation; an identically sized regression with permuted radius targets remains centered at zero. Boundary by boundary, median $R^2$ across split seeds stays at or above \layerRsqNonFinalMin{} everywhere except the last block, where it falls to \layerRsqFinalMin--\layerRsqFinalMax{} (Figure~\ref{fig:depth}). The band around the law is also thin in absolute terms: across models, the median token's radius differs from its predicted radius by \radiusErrorMedianMin--\radiusErrorMedianMax\%, and the 99th percentile by \radiusErrorTailMin--\radiusErrorTailMax\%. At split seed 1729, held-out $R^2$ remains 0.886--0.973 when fitting and evaluation are restricted to a bulk-only subset that excludes position-0 and cross-layer extreme-norm tokens (Supplementary Table S5). The fit is insensitive to the exact center and is not a position effect. Moving the center by 10\% of the median radius in a random direction changes model-median $R^2$ by at most \centerShiftMaxDeltaRsq. Position-0 tokens have an extreme radius that position alone captures, so we test position on the remaining tokens: there, position alone reaches $R^2$ of \positionOnlyMin--\positionOnlyMax, while direction reaches \directionNonFirstMin--\directionNonFirstMax, and still \withinPositionMin--\withinPositionMax{} after each position's mean log-radius is removed.

To identify which familiar geometry, if any, reproduces this radial organization, we compare Equation~\ref{eq:law} with a mean-centered low-rank-plus-isotropic ellipsoid, the position-0 sink direction, and the leading principal component on identical splits. A validation-selected diagonal quadratic measures how much curvature the linear rule leaves behind. Separately, we fit on WikiText-2 and apply the resulting law to C4, PG-19, and WikiText-103 without refitting.

\begin{table*}[t]
\centering
\small
\begin{minipage}[t]{0.59\textwidth}
\centering
\textbf{(a) Competing radial-shape predictors}\par\smallskip
\setlength{\tabcolsep}{2.8pt}
\begin{tabular*}{\linewidth}{@{\extracolsep{\fill}}lccccc@{}}
\toprule
& \multicolumn{3}{c}{Alternative accounts} & \multicolumn{2}{c}{Learned direction} \\
\cmidrule(lr){2-4}\cmidrule(lr){5-6}
Model & Ellips. & Sink & Top-PC & Linear & $+$ Quad. \\
\midrule
GPT-2          & 0.909 & 0.462 & 0.461 & 0.992 & 0.994 \\
SmolLM         & 0.684 & 0.927 & 0.927 & 0.984 & 0.995 \\
Pythia-160M    & 0.874 & 0.077 & 0.085 & 0.927 & 0.949 \\
Pythia-1.4B    & 0.868 & 0.253 & 0.336 & 0.974 & 0.988 \\
Qwen2.5        & 0.768 & 0.986 & 0.986 & 0.999 & 0.999 \\
Mistral-7B     & 0.896 & 0.663 & 0.716 & 0.981 & 0.988 \\
\bottomrule
\end{tabular*}
\end{minipage}
\hfill
\begin{minipage}[t]{0.37\textwidth}
\centering
\textbf{(b) Transfer without refitting}\par\smallskip
\setlength{\tabcolsep}{3.2pt}
\begin{tabular*}{\linewidth}{@{\extracolsep{\fill}}lccc@{}}
\toprule
Model & C4 & PG-19 & WT103 \\
\midrule
GPT-2          & 0.987 & 0.987 & 0.991 \\
SmolLM         & 0.968 & 0.976 & 0.982 \\
Pythia-160M    & 0.907 & 0.921 & 0.915 \\
Pythia-1.4B    & 0.956 & 0.956 & 0.968 \\
Qwen2.5        & 0.997 & 0.998 & 0.998 \\
Mistral-7B     & 0.966 & 0.976 & 0.978 \\
\bottomrule
\end{tabular*}
\end{minipage}
\caption{Geometric realizations and corpus transfer, reported as held-out log-radius $R^2$. (a) Model medians across boundaries and split seeds on identical data splits. The ellipsoid is a mean-centered low-rank-plus-isotropic surface; Sink and Top-PC use fixed directions; Linear is Equation~\ref{eq:law}; and $+$ Quad. adds validation-selected diagonal curvature. The comparison identifies whether radial relief follows a familiar fixed geometry or a learned directional coordinate. The constant-radius predictor has negative $R^2$ in every model, and its geometric operation appears in Table~\ref{tab:causal}. (b) Model medians across boundaries at split seed 1729 after applying the WikiText-2 law to C4, PG-19, and WikiText-103 without refitting. The learned linear coordinate exceeds the ellipsoid and both fixed axes; diagonal curvature improves it further, and the fitted relation transfers across corpora. Supplementary Table S1 and Figures S2--S3 give full shape diagnostics; Supplementary Table S2 gives transfer details.}
\label{tab:geometry-controls}
\end{table*}

The learned linear coordinate outperforms the ellipsoid and both fixed axes in all six models (Table~\ref{tab:geometry-controls}a). Adding diagonal curvature further improves the fit, and a model-free angular-neighborhood predictor is comparable and slightly stronger in Pythia-160M and Mistral-7B. The radial organization is therefore broader than one exact parameterization, while the learned linear axis remains its compact shared description. Without refitting, the same law transfers across all six models and three corpora (Table~\ref{tab:geometry-controls}b). Refitting on each target corpus recovers nearly the same axis, with cosine \axisTransferCosMin--\axisTransferCosMax{} to the source axis; across models that axis ranges from a single coordinate in GPT-2 to a distributed direction in Mistral-7B (Supplementary Section S2.6). The law is not reproduced consistently by the tested ellipsoid or fixed axes, and it transfers beyond WikiText-2. Supplementary Table S1 and Figures S2--S3 give the full shape and axis diagnostics; Supplementary Table S2 gives the transfer details.

The depth profiles reveal a shared exception. Prediction weakens at the final boundary in every model, most sharply in Pythia-160M, and the checkpoint trajectory also recedes after step 64,000. The weakening occurs where residual states cease to be reused by later blocks, but the exploratory terminal analysis does not identify its mechanism.

\subsection{Can the Predicted Radius Replace the Observed One?}

\begin{table*}[t]
\centering
\small
\setlength{\tabcolsep}{4.2pt}
\begin{tabular*}{\textwidth}{@{\extracolsep{\fill}}lrrrrrrrr@{}}
\toprule
& \multicolumn{2}{c}{Predict} & \multicolumn{2}{c}{Constant sphere} & \multicolumn{2}{c}{Radii permutation} & \multicolumn{2}{c}{Skip block} \\
\cmidrule(lr){2-3}\cmidrule(lr){4-5}\cmidrule(lr){6-7}\cmidrule(lr){8-9}
Model & KL & $\Delta$PPL & KL & $\Delta$PPL & KL & $\Delta$PPL & KL & $\Delta$PPL \\
\midrule
GPT-2          & \textbf{0.0012} & \textbf{0.07} & 0.4320 & 29.41 & 0.0345 & 2.10 & 0.1346 & 17.27 \\
SmolLM         & \textbf{0.0045} & \textbf{0.51} & 0.2671 & 24.42 & 0.1197 & 12.00 & 0.2388 & 23.54 \\
Pythia-160M    & \textbf{0.0206} & \textbf{1.03} & 0.2139 & 15.32 & 0.0910 & 7.13 & 0.8157 & 129.80 \\
Pythia-1.4B    & \textbf{0.0175} & \textbf{1.39} & 0.4148 & 56.36 & 0.0908 & 10.27 & 0.1604 & 20.51 \\
Qwen2.5        & \textbf{0.0109} & \textbf{1.38} & 0.1820 & 11.09 & 0.0188 & 1.50 & 0.1955 & 15.72 \\
Mistral-7B     & \textbf{0.0201} & \textbf{1.95} & 0.3285 & 31.97 & 0.2122 & 21.10 & 0.0907 & 10.52 \\
\bottomrule
\end{tabular*}
\caption{Behavioral cost of replacing one residual boundary, reported as median KL (nats) and relative perplexity change $\Delta$PPL (\%). The three radial edits hold centered direction fixed: Predict removes only residual radial error, the constant sphere removes all radius variation, and radii permutation preserves the position-conditioned radius distribution but re-pairs it with different directions. Skip block bypasses the full transformation. Bold marks the least damaging operation in every model.}
\label{tab:causal}
\end{table*}

A geometric law becomes computationally meaningful when its assigned radius can replace the observed one. Table~\ref{tab:causal} edits one residual boundary while preserving every centered direction. Predict installs the law's radius, the constant sphere erases radial relief, and radii permutation reassigns that relief to the wrong directions. Skipping the entire block provides a removal baseline.

Predict is the least damaging operation in every model, with median relative perplexity change below 2\%. The constant-radius sphere raises perplexity by 11.09--56.36\%, while radii permutation raises it by 1.50--21.10\%. The ordering holds at nearly every boundary: across all \causalBoundaries{} boundaries, Predict has lower KL than the constant sphere at \predictBeatsSphere{}, than radii permutation at \predictBeatsPermutation{}, and than skipping the block at \predictBeatsSkip{}, and its perplexity change stays below 5\% at \predictBelowFivePct{}, with an interquartile range of \predictPplQuartileLow--\predictPplQuartileHigh\%. The exceptions concentrate in single models: all \permutationExceptions{} boundaries where radii permutation beats Predict are in Qwen2.5, the skip exception is in Mistral-7B, and \aboveFiveTopCount{} of the \aboveFiveCount{} boundaries above 5\% are in Pythia-1.4B. The unchanged suffix can usually continue from the direction-predicted radius, but not nearly as well after radial erasure or mispairing.

Predict is also less damaging than skipping the block in every model. The constant sphere and radii permutation can fall on either side of this removal baseline, placing the radial operations on the scale set by deleting the full transformation.

The model-median pattern has late-stack exceptions of two kinds. At the final Pythia-160M boundary, geometric prediction itself deteriorates, and Predict reaches 1.68 KL and $+330\%$ relative perplexity; this is also the boundary where residual states cease to be reused by later blocks. A late Pythia-1.4B boundary shows the second kind: the fit stays high, at $R^2=0.960$, yet relative perplexity reaches $+17.3\%$, while that model's final boundary remains cheap. Accurate radial prediction is therefore not always sufficient for internal substitution, and the mechanism of this late weakening is left open.

The three edits also move states by different amounts. At the median boundary, Predict moves the median token by \displacementPredictPct\% of the boundary's median radius, the constant sphere by \displacementSpherePct\%, and radii permutation by \displacementPermutationPct\%. The sphere moves states \sphereOverPredictDisplacement{} times as far as Predict, yet its model-median KL is \sphereOverPredictKlMin{} to \sphereOverPredictKlMax{} times larger. To separate the coordinate from the size of the edit, the matched-dose experiment compares generic radial and first-order tangent perturbations at equal per-token Euclidean displacement. Across the three tested models, median paired tangent/radial KL ratios range from 1.4 to 37.9 across model--dose cells (Supplementary Figure S5). At these doses, the suffix is more sensitive to changing direction than to an equal-sized radial displacement.

\begin{table}[!tb]
\centering
\small
\setlength{\tabcolsep}{2.8pt}
\begin{tabular*}{\columnwidth}{@{\extracolsep{\fill}}lcc@{}}
\toprule
Model & KL ratio & 95\% interval \\
\midrule
GPT-2          & 1.12 & [0.96, 1.28] \\
SmolLM         & 0.98 & [0.91, 1.09] \\
Pythia-160M    & 1.25 & [1.12, 1.43] \\
Pythia-1.4B    & 3.85 & [3.48, 4.38] \\
Qwen2.5        & 1.35 & [1.20, 1.58] \\
Mistral-7B     & 1.42 & [1.22, 1.47] \\
\bottomrule
\end{tabular*}
\caption{Equal-displacement rotation control on 48 held-out text blocks. Both rotations keep every radius and move each state by Predict's displacement $\lvert\rho_\ell(\hat u)-r\rvert$. The off-law rotation turns $\hat u$ along the tangent projection of $w$, with the sign that increases the discrepancy $\lvert\log r-c-w^\top\hat u\rvert$; the transverse rotation turns it along a random direction that leaves $w^\top\hat u$ unchanged to first order, averaged over three draws. The KL ratio is off-law over transverse, median over boundaries, with 95\% intervals from a paired bootstrap over text blocks. A ratio above 1 means that leaving the law costs more than an equal move that keeps its prediction.}
\label{tab:rotation}
\end{table}

The matched-dose test separates radial from directional change, but not a move that breaks the law from one that keeps it. Table~\ref{tab:rotation} makes that comparison at fixed radius and fixed size. With $w$ fit only to log-radius, we rotate each centered direction by the angle that moves its state exactly as far as Predict does: either along the tangent projection of $w$, which changes the law's predicted radius, or along a random transverse direction, which leaves that prediction unchanged to first order. In Pythia-160M, Pythia-1.4B, Qwen2.5, and Mistral-7B, breaking the law costs \rotationExtraMin--\rotationExtraMax\% more KL than the matched move that keeps it, with 95\% intervals above 1. In GPT-2 and SmolLM the two costs cannot be distinguished, and in no model is breaking the law cheaper. The fitted coordinate therefore matters to the computation beyond the size of the edit. This does not show that the model evaluates the equation, and the mechanism remains open.

The law therefore does more than predict the states the model visits: its assigned radius is usually usable by the computation that follows.

\FloatBarrier

\section{Conclusion}

We began with a question about affine replacement: what geometric structure lets an approximate hidden state remain usable by the computation that follows it? Separating an affine description into translation and linear action led to a layer-local frame. Once each residual cloud is centered at its training-set barycenter, its states decompose into direction and radius, and a simple organization appears: one learned directional axis indexes log-radius.

Training develops this relation into the mature geometry. At initialization, centering a narrow random shell produces a lower-amplitude baseline with the orientation expected from shell geometry. In the Pythia-160M trajectory, the fit sharpens, radial variation grows by more than an order of magnitude, and constant-radius replacement increasingly changes the output distribution. Independently initialized trained endpoints also reverse the aggregate alignment seen in random networks. The mature law is therefore not merely inherited from the geometry of initialization.

Replacement shows what this organization contributes. Across six models, the direction-predicted radius is a faithful substitute at the typical boundary. A constant-radius sphere erases the radial relief, while radii permutation preserves its position-conditioned distribution but assigns it to the wrong directions; both damage next-token prediction in KL and relative perplexity. Direction and radius are not independent coordinates on the states these models visit. Their basis-level realization varies from concentrated to distributed, but their geometric relation is shared.

The experiments cover on-distribution residual states in decoder-only models up to 7B parameters. The optimization mechanism, final-boundary weakening, and extension to other architectures remain open, and the normalized write--read interpretation remains a hypothesis. Within that scope, affine replacement exposed the missing structure: not one privileged hidden coordinate, but a learned relation between where a residual state points and how far it extends. Training makes that relation part of the computation.

\section*{Acknowledgments}
We thank Protectline for funding this work and T\'el\'ecom Paris for providing cluster computing resources.

{\small
\bibliography{bibliography}
}

\twocolumn[{\centering\LARGE\bfseries Supplementary Material\par\vspace{1.5em}}]
\setcounter{section}{0}
\setcounter{figure}{0}
\setcounter{table}{0}
\renewcommand{\thesection}{S\arabic{section}}
\renewcommand{\thetable}{S\arabic{table}}
\renewcommand{\thefigure}{S\arabic{figure}}
\section{Scope}

This supplement records protocol and robustness details that would crowd the main narrative. Every numerical statement below is tied to a numbered table or figure, or to a committed result file with provenance metadata in the repository.

\section{Experimental Protocol}

\subsection{Models, Data, and Sites}

We evaluate GPT-2, SmolLM-135M, Pythia-160M/1.4B, Qwen2.5-1.5B, and Mistral-7B-v0.1 \cite{radford2019language,allal2024smollm,biderman2023pythia,qwen2025technical,jiang2023mistral}. Exact repository identifiers, revisions, tokenizer revisions, dtypes, and parameter counts are recorded in the committed metadata.

The primary corpus is WikiText-2 raw \cite{merity2017pointer}, tokenized into contiguous 128-token blocks. Validation text is partitioned by block 50/25/25 for geometric fitting; causal evaluation uses separate test text. The main site is the unnormalized block output before final model normalization.
The default fit uses 32,768 tokens, split seeds 1729--1733 (1729--1731 for Mistral), ridge candidates $10^{-6}$ through $10^2$ in decade steps, angular $k\in\{4,16,64\}$, and 200 bootstrap draws over complete token blocks.

\subsection{Fitting and Uncertainty}

At each boundary, the training-block mean defines the center. We then fit the intercept and direction coefficient by ridge regression on training blocks, choose the ridge factor from nine powers of ten on validation blocks, and evaluate once on untouched test blocks. The split is repeated over five seeds, or three for Mistral-7B. Layer-level 95\% intervals resample complete test blocks 200 times. The main table reports medians for readability; per-layer intervals remain in the machine-readable artifacts.

The constant-radius edit uses the median centered radius over the complete 32,768-token geometry sample after subtracting the training-block mean. Its causal evaluation uses separate held-out text.

The permutation null keeps validation and test targets intact but refits after randomly permuting log-radius targets among training rows, preserving the feature dimension, split sizes, and evaluation protocol. Angular nearest-neighbor estimates use training directions and report local test residual variance. Because observed neighborhoods do not shrink to a point, their smoothing inflates rather than suppresses local radial variance. The reported radial concentration is conservative under this finite-neighborhood bias.

\subsection{Block-Level Replacement versus Deletion}

The block-level instrument also separates substitution from removal. Splicing a full affine approximation of a block into the intact network is less damaging than skipping the block at 65 of 66 evaluated boundaries. Across all evaluated positions, model-median KL is 0.098 versus 0.135 in GPT-2, 0.113 versus 0.239 in SmolLM-135M, and 0.095 versus 0.160 in Pythia-1.4B. The affine replacement therefore retains more usable block structure than deletion at nearly every tested boundary.

\subsection{Checkpoint Trajectory Detail}

\begin{figure*}[!tb]
\centering
\includegraphics[width=\linewidth]{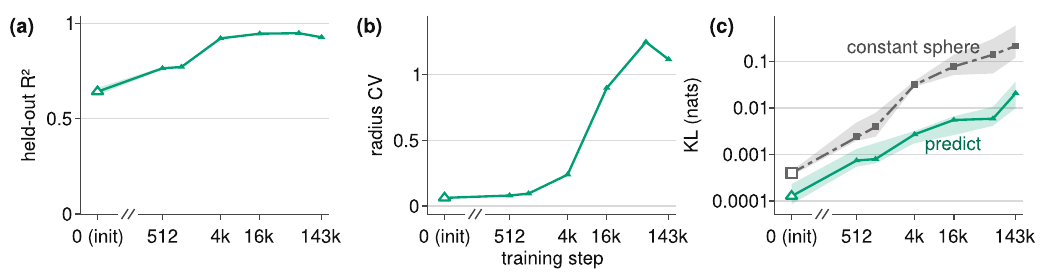}
\caption{Detailed Pythia-160M checkpoint trajectories underlying Figure~\ref{fig:maturation} of the main paper. From a checkpoint-specific training-set center, panels report (a) held-out direction--radius coupling, (b) radial variation, and (c) KL after Predict or the constant-radius sphere. Panels (a--b) show the median over 12 boundaries and five split seeds, with ribbons spanning each seed's boundary median; panel (c) shows the median and interquartile range over 12 boundaries from one causal split seed.}
\label{fig:supp-training}
\end{figure*}

The main figure places the checkpoint medians in one maturation map. Figure~\ref{fig:supp-training} separates the three coordinates and exposes their uncertainty without changing the common checkpoint protocol.

\subsection{Initialization Geometry and Axis Alignment}

The alignment diagnostic in the main paper asks whether the fitted linear term has the orientation expected from translating an approximately spherical random cloud. If states lie near a sphere of radius $R$ about the network's native zero and $h=\mu+r\hat u$, then
\[
r^2+2r\mu^\top\hat u+\lVert\mu\rVert^2\approx R^2.
\]
Expanding the positive solution around the typical radius gives $\log r\approx c-(\mu/R_0)^\top\hat u$. A negative $\cos(w,\mu)$ is therefore consistent with this shell-centering contribution. It is not an identity for arbitrary anisotropic clouds, and the observed cosines need not approach $-1$.

We instantiate GPT-2, SmolLM-135M, and Pythia-160M from their configurations with random seed 1729, then apply the same block-disjoint fitting protocol at every boundary. Model-median $\cos(w,\mu)$ is $-0.359$, $-0.433$, and $-0.338$, respectively. The corresponding trained endpoints have medians $+0.087$, $+0.235$, and $+0.097$. One early Pythia boundary is positive at random initialization, so the claim concerns model medians rather than every layer. The random configurations are independent draws rather than the exact ancestral weights of the trained checkpoints; Figure~\ref{fig:endpoint-alignment} compares an aggregate orientation statistic and does not track one fixed vector through optimization.

Held-out point clouds clarify the role of position-0 states. At Pythia-160M step zero, boundary 6 has bulk $\operatorname{sd}(\log r)=0.053$ and a position-0-to-bulk median radius ratio of $1.36$. The binary position split explains 20.4\% of log-radius variance, but held-out $R^2$ remains $0.617$ after position-0 tokens are removed, compared with $0.640$ overall. At the final checkpoint the same boundary has a ratio of $21.43$, while nonsink $R^2$ remains $0.863$. The initialized relation is therefore not solely a separated sink mode, and the mature relation remains predictive within the nonsink bulk.

\subsection{Shape Alternatives and Diagnostics}

Fixed-axis controls use either the position-0 template or the top output principal component. Mean-centered low-rank ellipsoids test a familiar even geometry, while validation-selected quadratic terms test whether the linear directional term is merely a fragment of a richer surface. Angular nearest neighbors estimate residual log-radius variation among similar directions without assuming the ridge model; they are competitive throughout and slightly exceed the affine fit in Pythia-160M and Mistral-7B. The affine model is therefore a compact substitutable law, not a claim of unique functional form.

\begin{figure}[!tb]
\centering
\includegraphics[width=\linewidth]{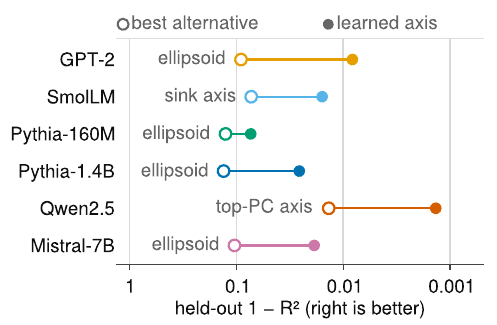}
\caption{Comparison of radial-shape predictors on identical held-out splits. The metric is unexplained log-radius variance (lower is better): a learned axis is compared with the best fixed alternative among a constant sphere, centered ellipsoid, sink axis, and top-PC axis. No fixed account is consistently competitive across all six models.}
\label{fig:supp-shape}
\end{figure}

\begin{figure}[!tb]
\centering
\includegraphics[width=\linewidth]{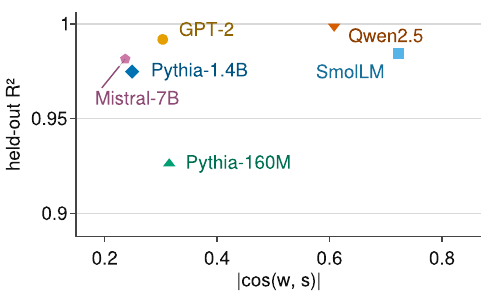}
\caption{Learned-axis fit against unsigned sink alignment $\lvert\cos(w,s)\rvert$, model medians over boundaries at split seed 1729. Strong sink alignment (SmolLM, Qwen2.5) coexists with weak alignment (Mistral-7B, Pythia-1.4B) at comparable fit quality.}
\label{fig:sink-alignment}
\end{figure}

Axis concentration is measured by the largest squared-coordinate share and by $\mathrm{PR}(w)=1/\sum_j(w_j/\lVert w\rVert)^4$. GPT-2 is strongly concentrated (92.9\% top-1 share, PR 1.2), whereas Mistral-7B distributes the learned axis broadly (8.5\%, PR 81.3); the remaining models interpolate between these endpoints. This range rules out a universal rogue-coordinate account. Table~\ref{tab:shape-classes} reports the full shape-class comparison, Figure~\ref{fig:supp-shape} isolates the strongest fixed alternative for each model, and Figure~\ref{fig:sink-alignment} relates the learned axis to the sink template. Fitted-center variants are retained as center-sensitivity checks; the primary center remains the training-set barycenter and is never optimized.

\begin{table}[t]
\centering
\small
\setlength{\tabcolsep}{2.8pt}
\begin{tabular*}{\columnwidth}{@{\extracolsep{\fill}}lcccccc@{}}
\toprule
& \multicolumn{4}{c}{Fixed shape classes} & \multicolumn{2}{c}{Learned axis} \\
\cmidrule(lr){2-5}\cmidrule(lr){6-7}
Model & Const. & Ellips. & Sink & Top-PC & Degree 1 & $+$\,Quad. \\
\midrule
GPT-2          & $<$0 & 0.909 & 0.462 & 0.461 & 0.992 & 0.994 \\
SmolLM         & $<$0 & 0.684 & 0.927 & 0.927 & 0.984 & 0.995 \\
Pythia-160M    & $<$0 & 0.874 & 0.077 & 0.085 & 0.927 & 0.949 \\
Pythia-1.4B    & $<$0 & 0.868 & 0.253 & 0.336 & 0.974 & 0.988 \\
Qwen2.5        & $<$0 & 0.768 & 0.986 & 0.986 & 0.999 & 0.999 \\
Mistral-7B     & $<$0 & 0.896 & 0.663 & 0.716 & 0.981 & 0.988 \\
\bottomrule
\end{tabular*}
\caption{Held-out $R^2$ by shape class, model medians across boundaries and split seeds. The classes are competing model families, not a monotone ladder. The ellipsoid is mean-centered and low-rank-plus-isotropic; it is antipodally even by construction. This parity is a property of the model class, not a measured symmetry of the data.}
\label{tab:shape-classes}
\end{table}

\subsection{Residual Thickness}

\begin{figure}[!tb]
\centering
\includegraphics[width=\linewidth]{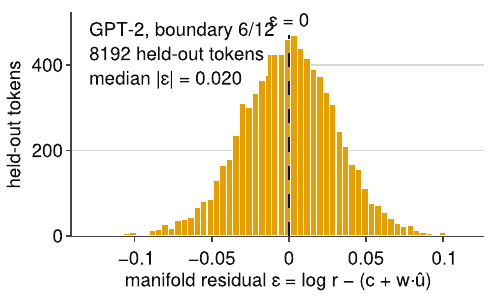}
\caption{Empirical distribution of the manifold residual $\epsilon$ on held-out tokens at the mid GPT-2 boundary. The median absolute residual corresponds to a 2.0\% relative radial error.}
\label{fig:residual-hist}
\end{figure}

Figure~\ref{fig:residual-hist} shows a narrow, zero-centered distribution of radial residuals $\epsilon$ at a mid GPT-2 boundary.

\section{Robustness Beyond the Main Table}

\subsection{Cross-Corpus Transfer}

We draw source blocks from the WikiText-2 validation split, fit the center and coefficients on the internal training partition, and select ridge strength on the internal validation partition. We then apply the law without refitting to C4 \cite{raffel2020exploring}, PG-19 \cite{rae2020compressive}, and WikiText-103 text passed through the same model. A corpus-native refit provides an upper comparison, and the cosine between source and target axes is meaningful because both live in the same hidden basis. Table~\ref{tab:supp-transfer} reports boundary medians at split seed 1729 for all six models. Corpus change weakens prediction modestly but preserves both the radial function and its axis.

\begin{table}[!tb]
\centering
\small
\setlength{\tabcolsep}{2.8pt}
\begin{tabular*}{\columnwidth}{@{\extracolsep{\fill}}lccc@{}}
\toprule
Model & \makecell[c]{Source-axis\\$R^2$} & \makecell[c]{Native-refit\\$R^2$} & \makecell[c]{Axis\\cosine} \\
\midrule
\multicolumn{4}{@{}l}{\textbf{C4}} \\
\quad GPT-2 & 0.9875 & 0.9910 & 0.9926 \\
\quad SmolLM & 0.9683 & 0.9824 & 0.9144 \\
\quad Pythia-160M & 0.9069 & 0.9505 & 0.9249 \\
\quad Pythia-1.4B & 0.9564 & 0.9855 & 0.9278 \\
\quad Qwen2.5 & 0.9975 & 0.9982 & 0.8880 \\
\quad Mistral-7B & 0.9661 & 0.9829 & 0.8171 \\
\addlinespace
\multicolumn{4}{@{}l}{\textbf{PG-19}} \\
\quad GPT-2 & 0.9866 & 0.9924 & 0.9908 \\
\quad SmolLM & 0.9762 & 0.9870 & 0.9050 \\
\quad Pythia-160M & 0.9206 & 0.9592 & 0.9128 \\
\quad Pythia-1.4B & 0.9562 & 0.9892 & 0.9228 \\
\quad Qwen2.5 & 0.9979 & 0.9993 & 0.8381 \\
\quad Mistral-7B & 0.9764 & 0.9877 & 0.8138 \\
\addlinespace
\multicolumn{4}{@{}l}{\textbf{WikiText-103}} \\
\quad GPT-2 & 0.9908 & 0.9914 & 0.9952 \\
\quad SmolLM & 0.9819 & 0.9844 & 0.9526 \\
\quad Pythia-160M & 0.9151 & 0.9218 & 0.9566 \\
\quad Pythia-1.4B & 0.9684 & 0.9734 & 0.9523 \\
\quad Qwen2.5 & 0.9984 & 0.9984 & 0.9184 \\
\quad Mistral-7B & 0.9781 & 0.9779 & 0.8449 \\
\bottomrule
\end{tabular*}
\caption{Cross-corpus transfer without refitting the source axis. Every value is a boundary median at split seed 1729.}
\label{tab:supp-transfer}
\end{table}

\subsection{Independent Pretraining Seeds}

Four independently trained Pythia-160M checkpoints reproduce the cross-seed geometric signature (Table~\ref{tab:supp-seeds}). Axes are not compared directly across seeds because hidden bases are unaligned; the appropriate replication targets are predictive fit, radial dispersion, sink alignment, and persistence between adjacent layers.

\begin{table}[!tb]
\centering
\small
\setlength{\tabcolsep}{2.8pt}
\begin{tabular*}{\columnwidth}{@{\extracolsep{\fill}}lcccc@{}}
\toprule
Run & $R^2$ & Radius CV & $\lvert\cos(w,s)\rvert$ & $\cos(w_\ell,w_{\ell-1})$ \\
\midrule
Main & 0.9261 & 1.118 & 0.3149 & 0.7383 \\
Seed 1 & 0.9306 & 1.069 & 0.2719 & 0.7859 \\
Seed 2 & 0.9509 & 1.518 & 0.3644 & 0.7933 \\
Seed 3 & 0.9507 & 1.364 & 0.5034 & 0.7574 \\
\bottomrule
\end{tabular*}
\caption{Median geometry across independently pretrained Pythia-160M seeds.}
\label{tab:supp-seeds}
\end{table}

\subsection{Activation Sites}

The law is strongest in the accumulated residual stream and remains visible after normalization, but it is weaker in isolated attention and MLP updates. This separates a property of the evolving state from a generic property of every vector emitted inside the block.

\begin{table}[!tb]
\centering
\small
\setlength{\tabcolsep}{2.8pt}
\begin{tabular*}{\columnwidth}{@{\extracolsep{\fill}}lccc@{}}
\toprule
Site & GPT-2 & SmolLM & Pythia-160M \\
\midrule
Block input & 0.9923 & 0.9842 & 0.9319 \\
Block output & 0.9918 & 0.9842 & 0.9261 \\
First norm output & 0.9892 & 0.9844 & 0.9599 \\
Second norm output & 0.9815 & 0.9813 & 0.9870 \\
Attention update & 0.7569 & 0.8007 & 0.8101 \\
MLP update & 0.7069 & 0.7539 & 0.7545 \\
\bottomrule
\end{tabular*}
\caption{Median held-out $R^2$ by activation site. Normalized sites are controls; the main claim concerns unnormalized residual boundaries.}
\label{tab:supp-sites}
\end{table}

\section{Causal Stratification}

For each edited boundary, the intact prefix produces the original activation, the intervention changes one geometric coordinate, and the intact suffix produces the comparison distribution. KL is computed per prediction position from the intact distribution to the edited distribution. Predict moves along the ray from $\mu$ and is not generally the Euclidean closest-point projection onto the fitted surface. Position-0 rows form the sink stratum. The radii permutation shuffles radii within positional groups while holding every direction fixed; a nonsink-only variant leaves position-0 rows untouched. This prevents an unrestricted sink-to-nonsink swap from standing in for tokenwise direction--radius coupling.

The secondary shuffles quantify how much coarse stratification matters. For each method, we take the median across its boundary and shuffle-seed rows within each model. Across the six resulting model medians, unrestricted permutation gives 0.260--1.551 KL, frequency-stratified permutation gives 0.254--1.509, radius-decile permutation gives 0.195--1.061, and nonsink-only permutation gives 0.007--0.235. At non-position-0 prediction sites, the position-matched radii permutation is 5.8--34.9 times as costly as Predict. These controls remain secondary because the position-matched permutation already preserves the main positional regime while directly testing tokenwise pairing.

\begin{figure}[!tb]
\centering
\includegraphics[width=\linewidth]{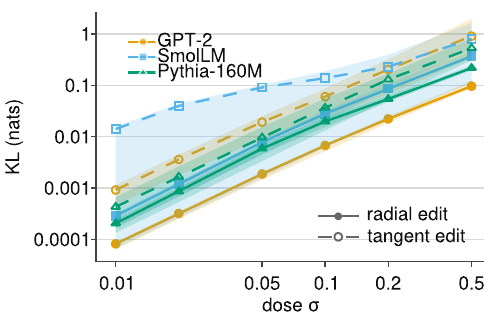}
\caption{Absolute matched-displacement dose response. Median KL with interquartile bands across boundaries and noise seeds, for radial (solid, filled markers) and tangent (dashed, open markers) edits of identical per-token norm. Both coordinates follow smooth dose curves; the tangent curve lies above the radial curve for every model and dose. The median of paired tangent/radial KL ratios spans 1.4 to 37.9 across model--dose cells.}
\label{fig:dose-absolute}
\end{figure}

The matched-dose experiment samples radial and tangent-direction displacements with identical per-token norms at each dose. Tangent vectors are projected orthogonally to the mean-centered radius before scaling; the resulting endpoint-radius change is second order in the dose. Figure~\ref{fig:dose-absolute} shows the absolute curves summarized in the main text. This calibration does not establish attraction to the fitted surface or a distance-to-manifold detector.

\section{Additional Analyses}

\subsection{Bulk-Only Geometry}

Table~\ref{tab:bulk-only} refits and evaluates the law after removing position-0 tokens and cross-layer extreme-norm tokens. This is a bulk-only protocol rather than a pure position stratification. It retains 98.0--99.2\% of tokens and preserves high held-out prediction in every model. Because these runs use split seed 1729, they establish a fleet-wide replication within the dominant token cloud rather than a multi-seed replacement for the primary analysis.

\begin{table}[!tb]
\centering
\small
\setlength{\tabcolsep}{2.8pt}
\begin{tabular*}{\columnwidth}{@{\extracolsep{\fill}}lcccc@{}}
\toprule
Model & All tokens & Bulk only & Bulk fixed & Kept \\
\midrule
GPT-2          & 0.992 & 0.946 & 0.037 & 99.2\% \\
SmolLM         & 0.984 & 0.937 & 0.479 & 99.2\% \\
Pythia-160M    & 0.926 & 0.886 & 0.106 & 98.9\% \\
Pythia-1.4B    & 0.975 & 0.973 & 0.081 & 99.2\% \\
Qwen2.5        & 0.999 & 0.944 & 0.231 & 99.2\% \\
Mistral-7B     & 0.981 & 0.942 & 0.045 & 98.0\% \\
\bottomrule
\end{tabular*}
\caption{Held-out prediction at split seed 1729. All tokens and Bulk only fit Equation~2 of the main paper separately with the same block-disjoint protocol. Bulk-only fitting and evaluation exclude every position-0 token and any token whose activation norm exceeds five times its boundary median at any layer; Kept gives the retained fraction. Bulk fixed is the strongest position-0, top-PC, or rogue-coordinate predictor when scored on the same bulk subset. The learned relation remains strong within the dominant token cloud rather than relying on a separated sink or extreme-norm regime.}
\label{tab:bulk-only}
\end{table}

\subsection{Terminal Readout}

This exploratory three-model analysis uses split seed 1729 and fits separate laws at the last block output and at the final-normalization output. At the last block output, held-out $R^2$ is 0.729, 0.794, and 0.416 for GPT-2, SmolLM, and Pythia-160M; Predict KL is 0.057, 0.030, and 1.683. At the final-normalization output, $R^2$ is 0.758, 0.890, and 0.990, while Predict KL is 0.253, 0.025, and 0.746. The fitted relation changes across final normalization, most strongly in Pythia-160M, but cheap substitution is not consistently restored. The normalized write--read explanation for terminal weakening remains a hypothesis.

\end{document}